\documentclass{article} 
\usepackage{iclr2027_conference,times}

\usepackage{amsmath,amsfonts,bm}

\def\eqref#1{equation~\ref{#1}}

\def\1{\bm{1}}

\DeclareMathAlphabet{\mathsfit}{\encodingdefault}{\sfdefault}{m}{sl}
\SetMathAlphabet{\mathsfit}{bold}{\encodingdefault}{\sfdefault}{bx}{n}

\usepackage{hyperref}
\usepackage{url}

\usepackage{graphicx}
\usepackage{wrapfig}
\usepackage{amssymb}
\usepackage{booktabs}
\usepackage{xcolor}
\usepackage[normalem]{ulem}   
\usepackage{placeins}
\usepackage{multirow}
\usepackage{siunitx}
\usepackage{tabularx}
\usepackage{array}

\newcommand{\paragraphc}[1]{\vspace{0.2em}\noindent\textbf{#1}}
\newcommand{\method}{GAS}

\definecolor{elvisgreen}{HTML}{d4a517}

\definecolor{wenhan}{HTML}{2E8B57}

\definecolor{zhenjia}{HTML}{0000ff}

\definecolor{zupurple}{RGB}{155, 89, 182}

\definecolor{andre}{HTML}{E67E22}

\newcommand{\website}{https://generative-action-synthesis.github.io}

\title{Generative Action Synthesis: Inferring Robot Actions from Kinematic Demonstrations}

\author{%
  \textbf{Elvis~Hsieh}$^{*1,2}$,
  \textbf{Wen-Han~Hsieh}$^{*1,3}$,
  \textbf{Zu~Wang}$^{1}$,
  \textbf{Jiahe~Pan}$^{1}$,\\
  \textbf{Andr\'{e}~Gon\c{c}alves~Gomes}$^{1}$,
  \textbf{Xiaowen~Qiu}$^{1}$,
  \textbf{Preston~Culbertson}$^{\dagger2}$,
  \textbf{Zhenjia~Xu}$^{\dagger1}$\\
  $^{1}$Genesis AI \quad
  $^{2}$Cornell University \quad
  $^{3}$Carnegie Mellon University
}

\iclrfinalcopy 
\begin{document}
\renewcommand{\thefootnote}{}
\footnotetext{$^{*}$ Equal Contribution, $^{\dagger}$ Equal Advising}
\maketitle
\lhead{Generative Action Synthesis}

\begin{figure}[h]
    \centering
    \includegraphics[width=1\linewidth]{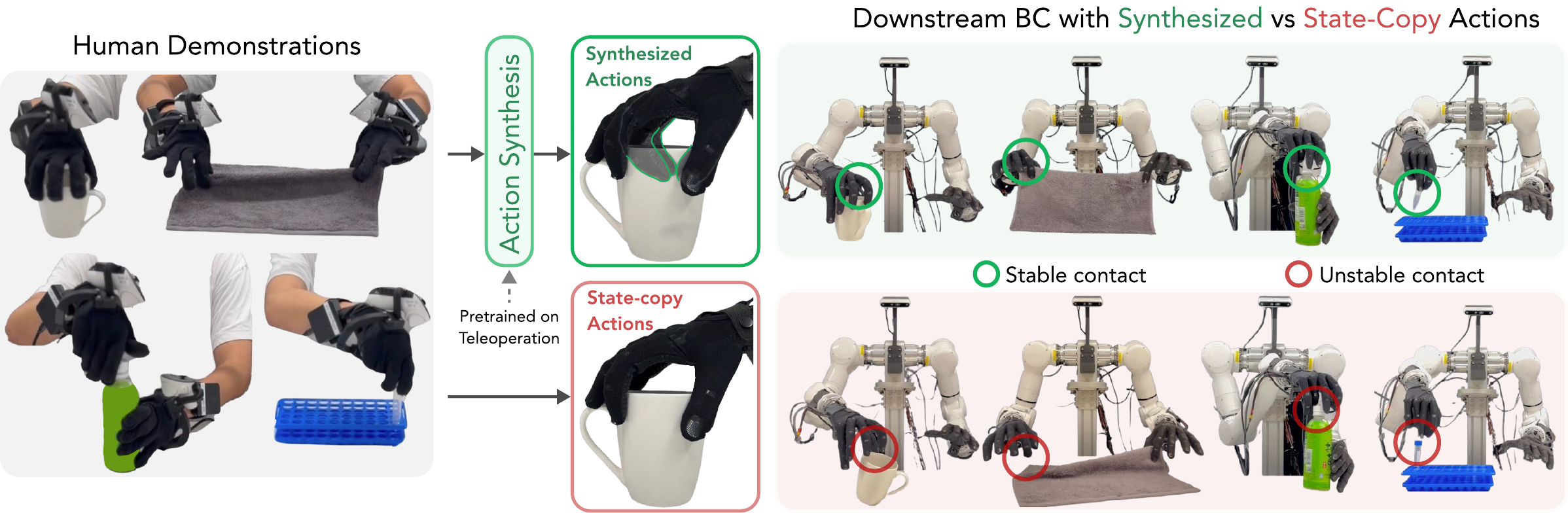}
    \caption{Generative Action Synthesis (\method{}) labels kinematic-only human demonstrations with synthesized robot actions. While glove demonstrations provide hand kinematics without the corresponding joint commands, \method{} synthesizes commands that sustain contact (green), rather than directly using retargeted joint states as actions (red). Policies trained on \method{}-labeled demonstrations maintain stable contact, whereas State-copy policies lose contact or form loose grasps.
    }
    \label{fig:teaser}
\end{figure}

\begin{abstract}
For dexterous hands, kinematic demonstrations from motion-capture gloves and DexUMI-style exoskeletons are easier and faster to collect than demonstrations collected via robot teleoperation, but they record only observed hand motion, not the corresponding joint commands. This missing information is crucial during contact, when applying forces to objects or the environment requires joint commands to differ from the hand's observed configuration. Robot teleoperation data directly capture this missing information through the residual between commanded joint targets and observed hand states. In this work, we propose Generative Action Synthesis (\method{}), which trains a conditional generative model of these residuals from robot teleoperation data and uses it to synthesize action labels for kinematic-only demonstrations. For each frame, the model uses past and future visual observations together with observed joint states to sample plausible command residuals for relabeling kinematic-only demonstrations. \method{} synthesizes useful actions zero-shot across diverse manipulation tasks beyond its training distribution, including mug grasping, towel folding, cap twisting, test tube insertion, USB unplugging, and Rubik's-cube manipulation. With these synthesized actions, we train policies for mug grasping, test tube insertion, cap twisting, and towel folding that achieve high success rates and outperform both naive state-as-action baselines and constant heuristic offsets. These results suggest that robot data can provide supervision for converting action-free kinematic demonstrations into useful training data for robot policies. More videos are available at \href{\website}{\textcolor[HTML]{2E8B57}{\website}}.
\end{abstract}

\begin{figure}[t]
    \centering
    \includegraphics[width=\linewidth]{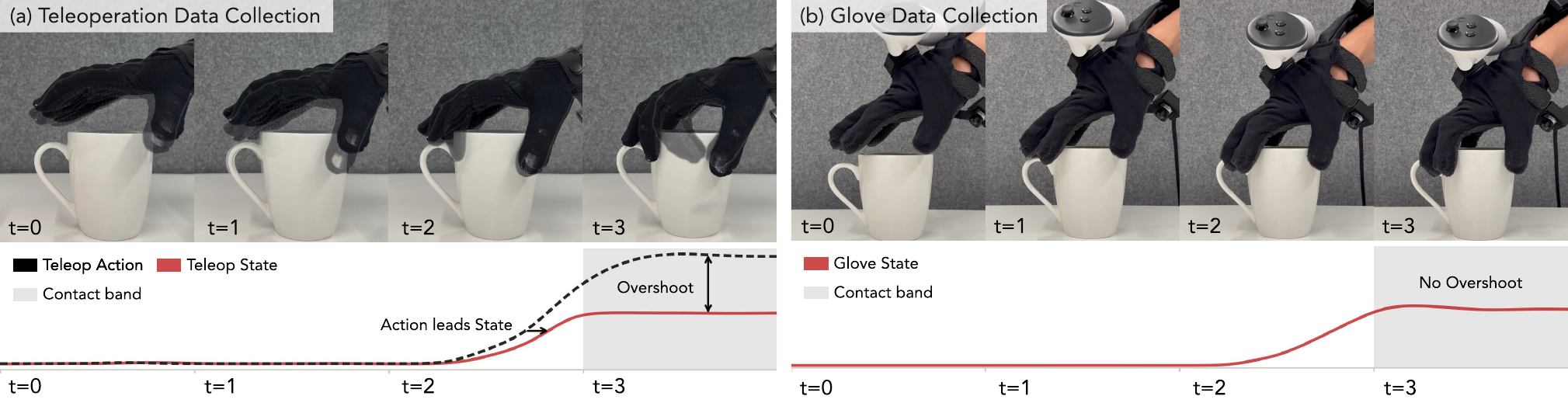}
    \caption{\textbf{Joint states and commanded actions differ during contact.} (a) Teleoperation records both measured joint states and commanded joint targets, visualized as solid and transparent hands, respectively. Commands lead the measured states during motion and specify further closure during contact. (b) Glove demonstrations record hand motion without the corresponding robot commands.}
    \label{fig:teleop}
\end{figure}

\section{Introduction}

Learning dexterous manipulation from demonstrations requires data that capture not only hand motion, but also the control commands that maintain effective physical interaction. Human-centric data collection interfaces, such as motion-capture gloves and UMI-style systems, provide an appealing way to collect manipulation data at scale because they do not require operating the target robot during data collection \citep{chi2024umi, xu2025dexumi,lin2026artglove}. However, a limitation of these systems is that they only capture hand and end-effector kinematics, rather than the robot joint-position commands required for control.

This distinction is less apparent in free space, where commanded and observed joint positions are near-identical. During contact, however, they diverge (Fig.~\ref{fig:teleop}). As a finger makes contact, its joint angle is constrained by the contact geometry, while the commanded joint angle can correspond to a configuration that would penetrate the object's surface. The difference between commanded and observed configurations therefore provides information about the commands needed to make, sustain, and regulate contact. A common approach is to use observed or retargeted joint states directly as action targets
\citep{wang2024dexcap}. However, a policy trained on these labels will simply reproduce the geometry of the demonstrated hand motion without reproducing the contact forces needed to perform manipulation.

One solution to this problem is to collect action data directly via teleoperation. During teleoperation, a human user sends closed-loop joint commands that account for contact and interaction forces, providing both the robot's observed motion and the joint commands that produced it. However, collecting large-scale teleoperation data is substantially slower and more cumbersome than using more natural interfaces such as motion-capture gloves. This raises the question: \emph{rather than using robot data to learn how to perform particular tasks, can we use it to learn the general relationship between observed kinematics and robot actions?} In particular, in this work we explore whether general, large-scale robot teleoperation data can be used to synthesize action labels for independently collected kinematic demonstrations.

We introduce \method{}, a generative action-synthesis framework for learning dexterous manipulation from human demonstrations. We first train a conditional flow-matching model~\citep{lipman2023flowmatching} on a multitask robot data corpus to predict joint-position command residuals from RGB observations and temporal joint-state context. By synthesizing actions offline, our model can condition on both past and future observations, providing context about the demonstrated interaction. We then use our model to relabel glove demonstrations of novel tasks not seen during synthesis-model training. Finally, we use the resulting action-labeled demonstrations to train visuomotor policies through behavior cloning.

We evaluate \method{} on tasks excluded from action-synthesis training, using open-loop replay across seven tasks and downstream policy learning across five tasks. Retargeted hand states can reproduce the demonstrated kinematics but often fail to maintain contact with objects. By synthesizing the missing action labels, \method{} substantially improves both replay success and downstream policy performance, with particularly large gains on contact-sensitive tasks such as mug grasping and test tube insertion. Under matched data-collection effort, glove-based collection yields more demonstrations than robot teleoperation, and policies trained on these demonstrations with synthesized action labels achieve higher average success. Together, these results suggest that robot teleoperation data can be used to learn a transferable mapping from observed hand kinematics to robot actions. This mapping synthesizes actions for independently collected human demonstrations of unseen tasks, making them a scalable source of training data for dexterous manipulation policies.



\section{Related Work}

\subsection{Human-centric data collection for dexterous manipulation}
Human-centric interfaces enable manipulation demonstrations to be collected without operating the target robot. UMI-style handheld systems~\citep{chi2024umi,choi2026umift,liu2025vitamin}, motion-capture pipelines~\citep{wang2024dexcap}, and glove or exoskeleton interfaces~\citep{xu2025dexumi,lin2026artglove,yin2025osmo,zhang2025doglove} capture human hand and end-effector motion that can be retargeted to robot embodiments. These systems greatly improve the scalability of data collection, but their supervision is fundamentally kinematic: the control commands that would produce the demonstrated interaction on the target robot are not directly observed. 

Prior systems address this gap through hardware or simple heuristics. For parallel-jaw grippers, UMI records only gripper width, and a fixed closing offset or close-until-contact rule is often sufficient for a single degree of freedom ~\citep{chi2024umi}. Dexterous hands, in contrast, must coordinate many joints across multiple, changing contacts with diverse geometry. DexUMI instead mounts the same tactile sensors on its exoskeleton as on the robot hand~\citep{xu2025dexumi}. Tactile sensing improves contact awareness~\citep{lin2025learning,liu2025vitamin,pan2026beyondbinary}, but tactile systems vary substantially in sensor layout, calibration, and signal characteristics, and many glove or UMI-style interfaces do not provide a common tactile representation. We therefore consider tactile-free kinematic demonstrations and learn to synthesize these commands from robot teleoperation data.

\subsection{Human-to-Robot Retargeting for Dexterous Manipulation}

Human-to-robot retargeting maps demonstrated human motion to robot embodiments by matching hand poses, fingertip configurations, or end-effector trajectories. Purely kinematic retargeting is effective for transferring motion across embodiments, but does not explicitly account for the physical interaction that gives rise to the demonstrated behavior.

Recent work therefore incorporates interaction constraints directly into the retargeting process. Demonstrated hand--object spatial and contact relations can be explicitly preserved during retargeting and subsequently realized through residual control~\citep{feng2026regrind,li2025maniptrans}. Other approaches use simulation to enforce interaction feasibility, combining motion and contact guidance with virtual object controllers~\citep{mandi2025dexmachina} or searching for dynamically feasible control sequences under virtual contact guidance~\citep{pan2025spider}. Reconstructed interaction models can similarly provide task-level constraints for obtaining robot behaviors consistent with demonstrated objectives~\citep{zhu2026chord}.

These methods improve the physical consistency of transferred trajectories, but primarily optimize the retargeted motion or interaction outcome. A complementary line of work infers missing action labels from observed state transitions or videos before using the relabeled demonstrations for behavior cloning~\citep{torabi2018behavioral,baker2022video}. In our setting, the demonstrations are collected from humans rather than the target robot, and during
contact the retargeted hand state alone does not determine the command needed
to sustain the interaction. We therefore synthesize robot hand commands from visual observations together with past and future joint-state context.

\subsection{Contact-Rich Dexterous Hand Manipulation}

Contact-rich manipulation with multifingered hands requires coordinating high-dimensional joint actions across multiple, evolving contacts. Prior work has addressed this challenge through improved sensing, physical modeling, and interaction-aware policy learning. Sim-to-real reinforcement learning has enabled dexterous grasping and bimanual manipulation through careful contact modeling, reward design, and robust perception ~\citep{qin2023dexpoint,lin2025twisting,hsieh2025learning}. Real-world imitation learning instead leverages robot teleoperation to acquire complex dexterous behaviors, with tactile and force sensing further improving contact awareness and force regulation~\citep{lin2025learning,heng2026vitacformer}. Together, these works demonstrate the importance of modeling physical interaction beyond purely kinematic motion for dexterous manipulation.

Existing approaches typically obtain executable action supervision either from simulation followed by sim-to-real transfer or directly from robot teleoperation. Our setting instead separates the source of control supervision from the source of downstream task demonstrations. Robot teleoperation provides supervision for a reusable action-synthesis model, which is applied zero-shot to human demonstrations of tasks excluded from its training corpus. The downstream visuomotor policies are then fine-tuned exclusively on human demonstrations labeled by \method{}, without task-specific robot teleoperation demonstrations. Moreover, these demonstrations are collected with a lightweight soft electromagnetic-field (EMF) sensing glove rather than an embodiment-specific exoskeleton, decoupling downstream data collection from both the target robot and robot-specific wearable hardware.

\section{Action Synthesis for Human Kinematic Demonstrations}

\begin{figure}[t]
    \centering
    \includegraphics[width=\textwidth]{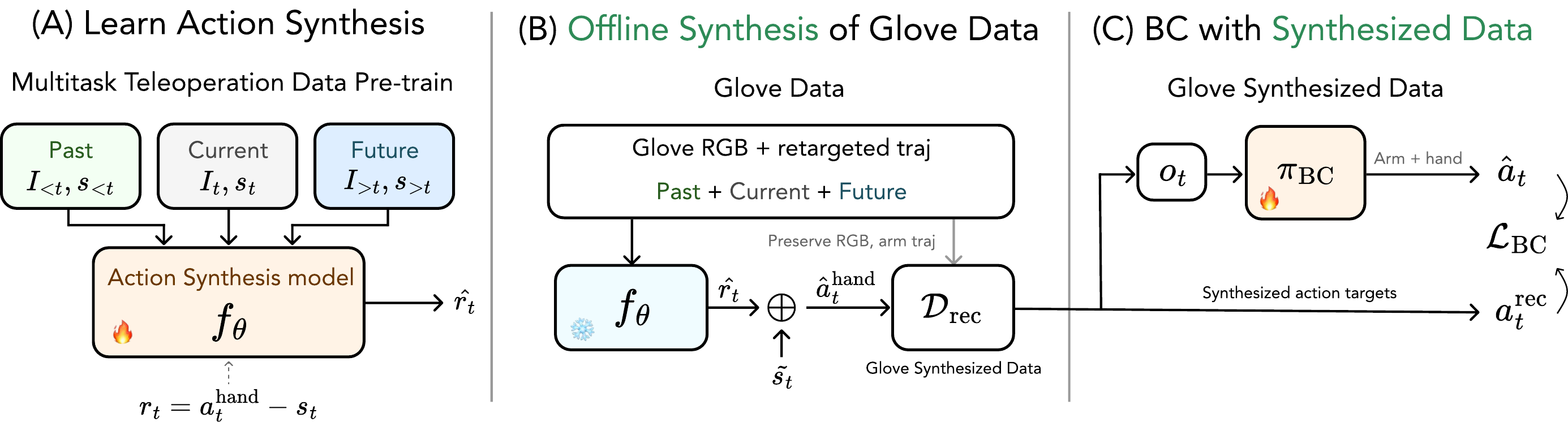}
    \caption{\textbf{An overview of our approach.} We first train a multimodal action-synthesis model on a broad set of robot teleoperation pretraining data to learn the relationship between measured hand states and commanded joint targets. We then apply the model to synthesize contact-aware hand actions for task-disjoint glove demonstrations. Finally, we train visuomotor behavior-cloning policies on the synthesized demonstrations to obtain coordinated arm--hand manipulation.}
    \label{fig:framework}
\end{figure}

An overview of our method is shown in Figure~\ref{fig:framework}. It consists of three stages. First, we train an action-synthesis model on multitask robot data to learn command--state residuals from visual observations and temporal joint-state context (Sec.~\ref{subsec:recovery_training}). We then apply the frozen model to synthesize action labels for human glove demonstrations of unseen tasks (Sec.~\ref{subsec:offline_relabeling}). Finally, we use the labeled demonstrations to fine-tune visuomotor policies through behavior cloning (Sec.~\ref{subsec:bc}).

\subsection{Learning Action Synthesis from Teleoperation}
\label{subsec:recovery_training}

Robot teleoperation provides direct supervision for the discrepancy between
measured hand configurations and commanded joint targets during physical
interaction. Let $s_t$ denote the measured joint positions of both hands and
$a_t$ the corresponding joint-position commands. Each demonstration also contains synchronized multi-view RGB images $\mathcal{I}_t$. We group these with the joint states into an observation window $\mathbf{o}_t = \big(s_{t-H+1:t+F},\, \mathcal{I}_{t-H+1:t+F}\big)$, where $H$ and $F$ are the history and future horizons. RGB observations are sampled from this window at the temporal offsets specified in Appendix~\ref{app:gas_details}. We train the action-synthesis model on diverse multitask robot data and evaluate its transfer to downstream tasks unseen during training.

\noindent\textbf{Residual action representation.} Instead of predicting the absolute command $a_t$, we parameterize the synthesized action as a residual relative to the measured state $s_t$,
\begin{equation}
    r_t = a_t - s_t.
    \label{eq:residual}
\end{equation}
This representation isolates the measured configuration from the learning target and focuses the model on the command--state discrepancy, including discrepancies arising from contact and actuator dynamics. We model chunks of $C$ residuals, $\mathbf{R}_t = r_{t:t+C-1}$, conditioned on the observation window:
\begin{equation}
    p_{\theta}\!\left(\mathbf{R}_t \mid \mathbf{o}_t\right).
    \label{eq:synthesis}
\end{equation}

Since action synthesis is performed offline, the model can be conditioned on both past and future observations. Future observations provide additional information about the physical interaction that followed a command, which is particularly useful when the commanded closure is not directly observable from the current joint configuration alone. Even with this context, the observed interaction only partly determines the command, particularly during contact. We therefore estimate the expected residual given the observation window by averaging samples from the action-synthesis model.

\noindent\textbf{Generative residual modeling.}
We model the conditional distribution of residual-action chunks using conditional flow matching~\citep{lipman2023flowmatching}, following prior work on generative action-chunk modeling for robot manipulation
~\citep{chi2023diffusionpolicy,zhao2023learning}. Let $x_1$ denote a standardized residual-action chunk and $c_t$ the
conditioning representation of the corresponding proprioceptive and multi-view visual context. We sample $x_0\sim\mathcal{N}(0,I)$ and
$\lambda\sim\mathcal{U}[0,1]$ and define the linear interpolation
\begin{equation}
    x_\lambda = (1-\lambda)x_0 + \lambda x_1.
\end{equation}
We train a conditional velocity field
$v_\theta(x_\lambda,\lambda,c_t)$ to predict the velocity of this path,
\begin{equation}
    \mathcal{L}_{\mathrm{FM}}
    =
    \mathbb{E}_{x_0,x_1,\lambda}
    \left[
    \left\|
    v_\theta(x_\lambda,\lambda,c_t) - (x_1-x_0)
    \right\|_2^2
    \right].
    \label{eq:fm}
\end{equation}
At inference, we sample Gaussian noise and integrate the learned velocity field from $\lambda=0$ to $1$ to generate residual-action chunks. We draw $K$ samples per window and use their mean as the expected residual prediction. The synthesized residuals are then added to the retargeted hand states to obtain joint-position commands. 

\subsection{Offline Action Synthesis for Human Demonstrations}
\label{subsec:offline_relabeling}

After training, the frozen action-synthesis model labels human demonstrations of tasks outside its training corpus, with no target-task fine-tuning or additional robot data. Let $\tilde{s}_t$ denote the retargeted hand configuration in a glove demonstration. During action synthesis, $\tilde{s}_t$ serves as the state input in place of the measured robot state used during \method{} training, while the recorded glove RGB observations provide the visual context. We use the same observation preprocessing and normalization statistics as during action-synthesis training.

\noindent\textbf{Residual synthesis.}
For each query time $t$, the frozen model samples $K$ residual-action chunks conditioned on the surrounding state and visual context. Because the demonstrations are available offline, action synthesis can use both past and future observations. Following  ACT~\citep{zhao2023learning}, we query the model at every frame and ensemble predictions from overlapping chunks. We first average the $K$ samples within each chunk and then uniformly average predictions from all chunks covering frame $t$. The resulting residual is converted back to joint-angle units and added to the retargeted hand configuration to obtain the synthesized command.

The synthesized commands replace the kinematic hand-action labels in the human demonstrations, while the recorded RGB observations and retargeted end-effector trajectories remain unchanged. The resulting dataset therefore preserves the demonstrated target-task behavior while augmenting it with hand commands synthesized from the control structure learned on robot teleoperation.

\subsection{Behavior Cloning with Synthesized Data}
\label{subsec:bc}

The glove dataset, augmented with synthesized actions, provides complete visuomotor demonstrations for downstream policy learning. Each demonstration
retains the recorded visual observations and retargeted end-effector
trajectories, while its hand-action targets are replaced by the hand commands synthesized in Sec.~\ref{subsec:offline_relabeling}. 

\noindent\textbf{Visuomotor policy.}
We train a flow-matching behavior-cloning policy $\pi_{\mathrm{BC}}$ that maps multi-view RGB observations, end-effector poses, hand-joint states, and a task instruction to arm--hand action chunks. A DiT-style action model jointly predicts future end-effector targets and synthesized hand joint-position commands, enabling coordinated bimanual arm--hand control. The policy is trained with the same flow-matching objective as the synthesis model (Eq.~\ref{eq:fm}), initialized from a pretrained manipulation checkpoint (Sec.~\ref{sec:experimental_setup}), and trained on the synthesized demonstrations. Architecture, optimization, and inference details are provided in Appendix~\ref{app:bc_details}.

\section{Experiments}
\label{sec:experiments}


In this section, we evaluate whether \method{} can turn human demonstrations into effective training data for dexterous manipulation policies. We study two main questions: (1) Can \method{}, an action-synthesis model trained on a separate multitask robot data corpus, synthesize useful action labels for diverse unseen tasks? (2) Can policies trained on human demonstrations with synthesized actions attain comparable task performance to policies trained on task-specific robot teleoperation demonstrations? Together, these experiments evaluate whether action synthesis produces useful labels for unseen tasks and whether the labeled human demonstrations can reduce data collection effort while maintaining downstream policy performance.

\subsection{Experimental Setup}
\label{sec:experimental_setup}
\paragraphc{Robot setup.}
Our system consists of a pair of Tianji robot arms, each equipped with a 20-DoF Wuji Hand v1. The hands are controlled through joint-position targets at 30~Hz. Visual observations are captured at 30~Hz using an Intel RealSense D455 for the egocentric view and two wrist-mounted RGB cameras. Visual observations, measured joint states, and commanded joint targets are time-synchronized during robot deployment.

\paragraphc{Human demonstration collection.} We collect human demonstrations using the interface shown in Figure~\ref{fig:data_collection} (Appendix~\ref{app:data_effort}). We use Meta Quest 3 to capture arm positions and orientations, and Wuji Glove 1.0 to capture fingertip positions and orientations. An Intel RealSense D455 provides the egocentric view, and two wrist-mounted RGB cameras provide the wrist views.

\paragraphc{Policy initialization.} All BC policies are initialized from the same in-house checkpoint, pretrained on 3,381 robot teleoperation episodes of pick-and-place tasks from the \method{} training corpus (Table~\ref{tab:training_tasks}). None of these pretraining data come from the evaluation tasks, and no robot data of the evaluation tasks is used at any stage. Since the policy is trained on glove demonstrations but deployed with the robot hand in view, this initialization helps bridge the visual gap between the gloved human hand and the robot hand.

\paragraphc{Metrics.}
We evaluate each task and condition over 20 real-world trials with matched initial object configurations. For downstream policies, we report progress ratio, the fraction of ordered task stages completed, and success rate, the fraction of trials completing all stages. For action replay, we report success rate. Violin plots show Bernoulli success-rate posteriors under a uniform Beta prior, with empirical rates marked as point estimates. Letters indicate pairwise statistical comparisons; methods sharing a letter do not differ significantly at the specified threshold. Scoring criteria, statistical analysis, and initialization details are provided in Appendix~\ref{app:eval_protocol}.



\begin{figure}
    \centering
    \includegraphics[width=\linewidth]{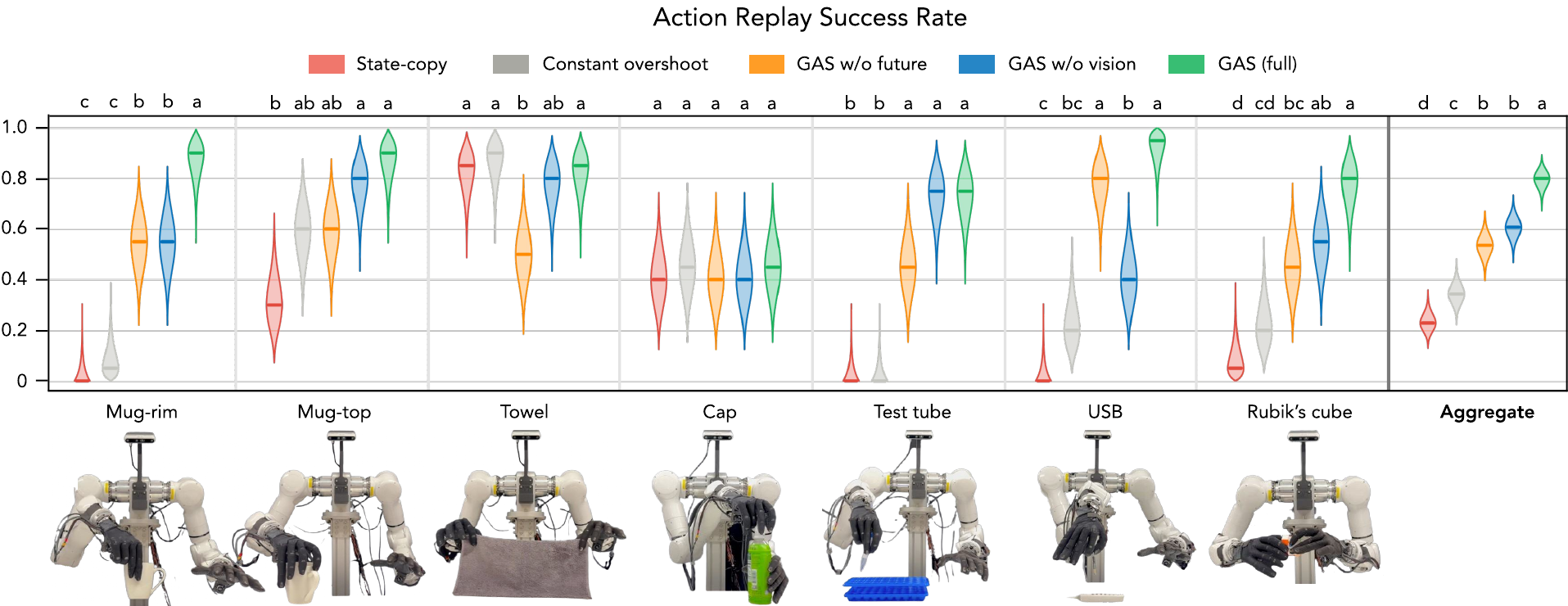}
    \caption{\textbf{Zero-shot action replay on seven unseen tasks.} Glove demonstrations are replayed open-loop with identical retargeted arm commands; conditions differ only in hand commands. The violin plots show Beta posteriors over success rate from 20 trials per task and condition. Letters denote compact letter displays from pairwise Fisher's exact tests ($\alpha=0.05$); shared letters indicate no significant difference. \method{} (full) achieves the highest aggregate success, with the largest gains on contact-sensitive tasks.}
    \label{fig:openloop_eval}
    \vspace{-0.5em}
\end{figure}
 
\subsection{Do Synthesized Actions Transfer Beyond the Training Corpus?}
\label{sec:cross_task}
We first ask whether an action-synthesis model learned from a separate multitask robot data corpus can synthesize useful action labels for human demonstrations beyond its training distribution. We evaluate this in two ways: (1) directly replaying synthesized actions on the robot, and (2) training behavior-cloning (BC) policies on human demonstrations labeled by \method{}. None of the evaluation tasks appear in the teleoperation corpus used to train \method{}, and the action-synthesis model is applied zero-shot, without target-task adaptation. 

\paragraph{Action synthesis replay.}
Given a human glove demonstration of an unseen task, we replay it on the robot using retargeted arm commands together with hand commands produced by each labeling method. Every replay condition uses the same arm commands, differing only in hand commands. We evaluate seven tasks: mug-rim grasping, mug-top grasping, towel folding, cap twisting, test tube insertion, USB unplugging, and Rubik's-cube manipulation. These tasks differ in grasp configuration, contact regime, and finger-motion pattern. Replay directly evaluates the synthesized actions independently of downstream policy learning.

\begin{wrapfigure}{r}{0.50\columnwidth}
    \centering
    \includegraphics[width=\linewidth]{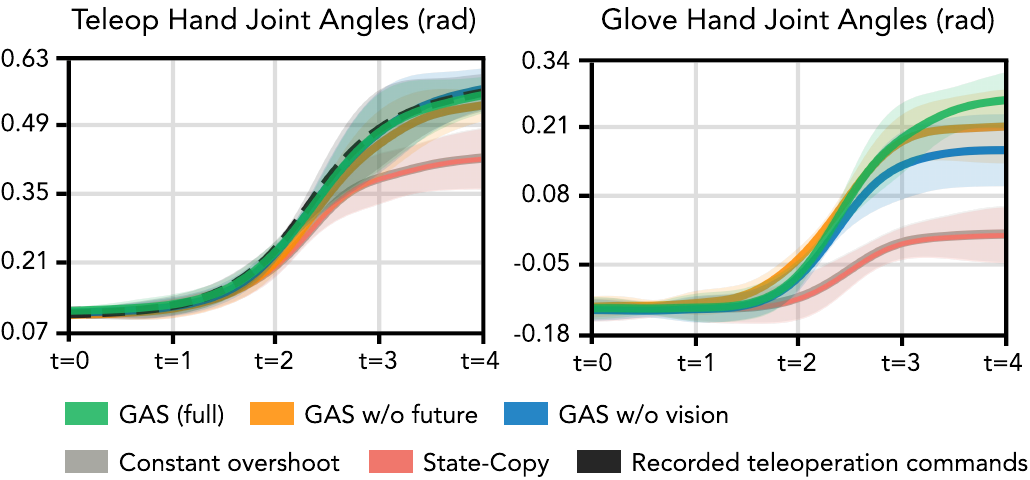}
    \caption{\textbf{Action synthesis on teleoperation (left) and glove demonstrations (right).} Joint commands during mug-top grasping. Synthesized commands reproduce teleoperation overshoot and introduce overshoot relative to State-copy on glove demonstrations. Curves show mean and standard deviation over five randomly selected evaluation episodes aligned at grasp onset.}
    \label{fig:ablation}
\end{wrapfigure}

We compare three labeling strategies. \emph{State-copy} uses the retargeted hand states directly as action targets. \emph{Constant overshoot} adds a fixed offset to each retargeted joint state, computed as that joint's mean command--state residual $a_t-s_t$ in Eq.~\ref{eq:residual} over all frames in the \method{} training corpus. \emph{\method{} (full)} synthesizes interaction-dependent commands from visual and temporal kinematic context. We also ablate two sources of context. \emph{\method{} w/o vision} removes RGB observations while retaining the same temporal hand-state context. \emph{\method{} w/o future} removes future observations while retaining past and current observations, testing whether offline access to subsequent observations improves synthesis. All action-synthesis variants are trained on the same source teleoperation corpus. Figure~\ref{fig:ablation} illustrates the hand commands produced by these methods on teleoperation and glove demonstrations, with recorded teleoperation commands shown as a reference in the left panel.

\emph{Replay results.}
\method{} improves average replay success over State-copy by 57.1 percentage points (Fig.~\ref{fig:openloop_eval}). Constant overshoot improves performance on some tasks but does not consistently match the full model, indicating that the required command--state correction cannot be captured by a single task-independent offset. The largest gains occur on tasks requiring sustained or precise contact, such as mug grasping and test tube insertion, where reproducing the observed hand configuration alone is often insufficient to maintain interaction forces.

\emph{Context ablation.} Removing RGB observations reduces performance on tasks such as USB unplugging, indicating that hand states alone can provide insufficient information about the hand--object interaction. Removing future observations has a larger effect than removing vision on mug-top grasping, towel folding, and Rubik's-cube manipulation, suggesting that subsequent motion provides additional cues for synthesizing suitable commands. Combining visual observations with past and future joint states yields the highest average replay success.

\begin{figure}[t]
    \centering
    \includegraphics[width=\linewidth]{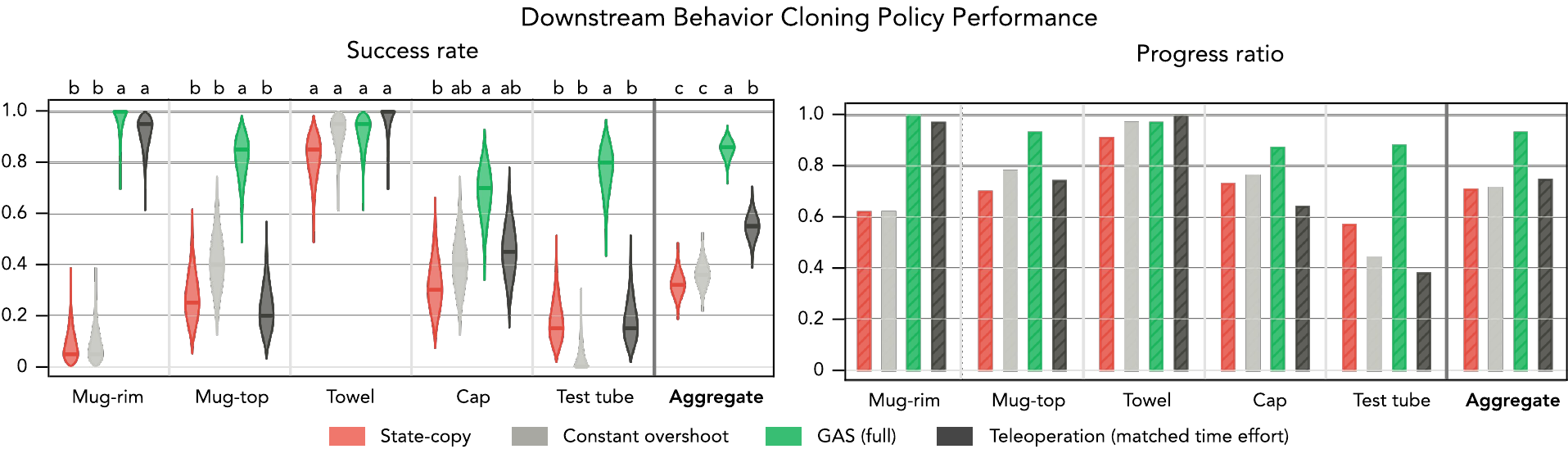}
    \caption{\textbf{Downstream policy performance on five unseen tasks.} BC policies are trained on the same glove demonstrations with different hand-action labels, and compared with policies trained on task-specific robot teleoperation demonstrations collected under matched collection effort (Sec.~\ref{sec:teleop_comparison}).}
    \vspace{-0.5em}
    \label{fig:real_world_eval}
\end{figure}

\paragraph{Downstream policy learning.}
We then fine-tune BC policies on human glove demonstrations for five real-world dexterous manipulation tasks: mug-rim grasping, mug-top grasping, towel folding, cap twisting, and test tube insertion, following the setup in Sec.~\ref{subsec:bc}. We compare policies trained with State-copy, Constant overshoot, and \method{} (full) labels. These conditions use the same glove demonstrations and differ only in their hand-action labels. Figure~\ref{fig:real_world_eval} also includes a teleoperation baseline, whose collection protocol and comparison are described in Sec.~\ref{sec:teleop_comparison}. All conditions use the same pretrained initialization, policy architecture, observation modalities, and training protocol.

\emph{Policy results.}
Policies trained with \method{} labels improve average task success over State-copy by 54 percentage points (Fig.~\ref{fig:real_world_eval}). The largest improvements occur on mug-rim grasping, mug-top grasping, and test tube insertion, with a smaller gain on cap twisting and little difference on towel folding.

\begin{figure}[t]
    \centering
    \includegraphics[width=\linewidth]{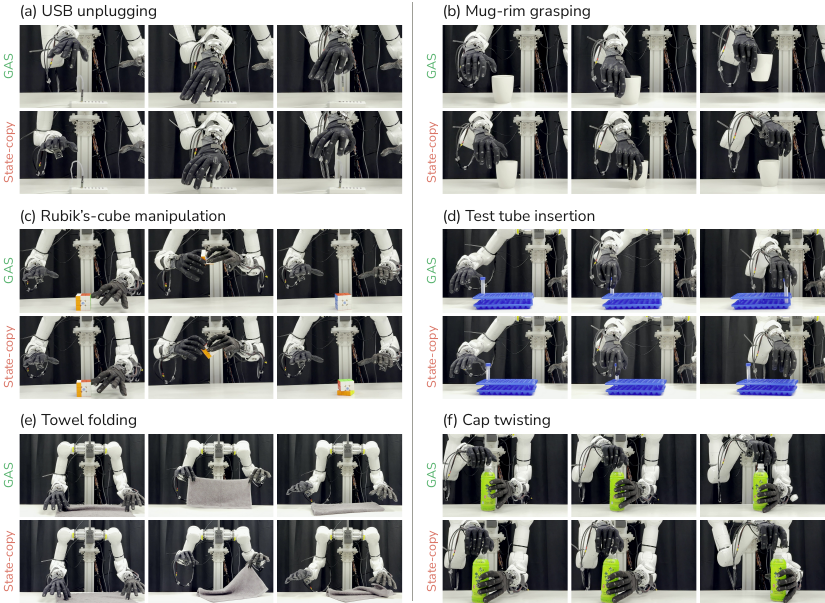}
    \caption{\textbf{\method{}-labeled vs.\ State-copy human kinematic data on the real robot.} Top row of each panel: \method{}; bottom row: State-copy. Left, open-loop replay with identical arm commands: \method{} pulls the USB connector out (a), rotates the cube (c), and folds the towel (e), while State-copy leaves the connector seated, does not complete the rotation, and fails to pick up the towel's two edges. Right, behavior cloning: the \method{} policy lifts the mug (b), inserts the test tube (d), and twists the cap off the bottle (f), while State-copy policies leave the mug on the table and the tube near its starting position, and are still twisting with the cap on after 100~s. Success rates are in Figs.~\ref{fig:openloop_eval} and~\ref{fig:real_world_eval}.}
    \label{fig:qualitative}
\end{figure}

\emph{Qualitative behavior.} 
State-copy policies often reach the object and establish contact but fail to lift it (Fig.~\ref{fig:qualitative}), indicating that reproducing grasp geometry does not guarantee a sustained grasp. During cap twisting, State-copy policies reproduce the twisting motion but require more cycles and frequently time out. Policies trained with synthesized labels instead use smaller twisting sweeps, allowing more frequent finger contact with the cap. The smaller improvement on towel folding may be due to towel deformability, which reduces sensitivity to precise joint-position commands during grasping.

\subsection{Can Glove Demonstrations Match Teleoperation for Policy Learning?}
\label{sec:teleop_comparison}
We next ask whether policies trained on glove demonstrations labeled by \method{} can match policies trained on task-specific robot teleoperation demonstrations. We evaluate this in three ways: (1) comparing the number of demonstrations each interface yields per person-hour, (2) comparing the downstream performance of BC policies trained on each data source at matched collection effort, and (3) comparing policy performance at matched episode counts.

\paragraph{Data collection and policy training.}
For each of the five tasks, we collect a task-specific robot teleoperation dataset and a glove dataset, retaining only successful episodes. Teleoperation requires two people: an operator, who controls the robot hands with MANUS motion-capture gloves, and a second person who resets the scene and monitors
the robot. Glove collection requires one person, who manipulates the objects directly and resets the scene. We therefore measure collection effort in person-hours. We fine-tune one BC policy on each teleoperation dataset and another on the corresponding glove dataset labeled by \method{} (full), using the same architecture, pretrained initialization, observation modalities, and training protocol (Sec.~\ref{subsec:bc}).

\paragraph{Collection effort.}
In timed 15-minute collection trials, which include resets, re-randomization, and failed attempts, glove collection yields 1.55--3.59$\times$ as many successful demonstrations as teleoperation, or 3.1--7.2$\times$ as many per person-hour (Appendix~\ref{app:data_effort}). At these rates, the glove datasets, which contain 2.3--3.6$\times$ as many episodes as the teleoperation datasets, required similar or fewer person-hours. This trend is consistent with prior reports of higher collection throughput for wearable and handheld interfaces than for robot teleoperation~\citep{wang2024dexcap,chi2024umi,tao2025dexwild}.
\paragraph{Policy performance at matched collection effort.}
We compare policies trained on \method{}-labeled glove demonstrations and policies trained on robot teleoperation data under the evaluation protocol in Sec.~\ref{sec:experimental_setup}: 20 trials per task over randomized initial configurations shared across conditions. At matched collection effort, policies trained on \method{}-labeled glove demonstrations achieve higher average success than teleoperation policies, 86\% versus 55\% across the five tasks (Fig.~\ref{fig:real_world_eval}).

\begin{table}[t]
\centering
\small
\caption{\textbf{BC policy performance at matched episode count and matched collection
effort.} \emph{Teleop.}:
task-specific robot teleoperation demonstrations. \emph{Glove (eps.)}: \method{}-labeled glove demonstrations subsampled to the teleoperation episode count. \emph{Glove (effort)}: the full \method{}-labeled glove dataset collected with matched
collection effort. Policies trained with \method{}-labeled demonstrations can achieve similar performance to policies trained on robot teleoperation demonstrations at matched episode count, and higher at matched collection effort.}
\label{tab:matched_episodes}
\setlength{\tabcolsep}{3.5pt}
\begin{tabular*}{\linewidth}{@{\extracolsep{\fill}}lrrrrrrrr@{}}
\toprule
& \multicolumn{2}{c}{Episodes}
& \multicolumn{3}{c}{Success rate}
& \multicolumn{3}{c}{Progress ratio} \\
\cmidrule(lr){2-3}\cmidrule(lr){4-6}\cmidrule(l){7-9}
Task
& \shortstack{Teleop. /\\Glove (eps.)} & \shortstack{Glove\\(effort)}
& Teleop. & \shortstack{Glove\\(eps.)} & \shortstack{Glove\\(effort)}
& Teleop. & \shortstack{Glove\\(eps.)} & \shortstack{Glove\\(effort)} \\
\midrule
Mug-rim   & 150 & 450     & 100\% & 90\% & 100\%  & 100\% & 98\% & 100\% \\
Mug-top   & 301 & 691     & 40\%  & 20\% & 100\%  & 84\%  & 76\% & 100\% \\
Test tube & 300 & 981     & 40\%  & 30\% & 80\%   & 64\%  & 58\% & 88\%  \\
Cap       & 300 & 1{,}081 & 80\%  & 60\% & 70\%   & 92\%  & 84\% & 88\%  \\
\midrule
Average   &     &         & 65\%  & 50\% & 87.5\% & 85\%  & 79\% & 94\%  \\
\bottomrule
\end{tabular*}
\end{table}

\paragraph{Policy performance at matched episode count.}
To separate label quality from dataset size, we subsample each glove dataset to the teleoperation episode count, label it with \method{}, and retrain the BC policy with all other settings unchanged. Since larger datasets can also help by covering more variation in the scene, we evaluate these policies under a single fixed initial configuration to limit variation at evaluation time. We run 10 trials per task on mug-rim grasping, mug-top grasping, test tube insertion, and cap twisting (Table~\ref{tab:matched_episodes}). With episode count matched and the initial configuration fixed, teleoperation policies achieve higher success rates on all four tasks. This is expected: teleoperation data serve as an oracle, recording the robot's true commands, whereas \method{} infers them from human demonstrations without robot data of the target task. Under the same evaluation protocol, \method{} policies trained at matched collection effort reach 87.5\%. The advantage of glove data at matched collection effort therefore comes from collecting more demonstrations per person-hour, and \method{} supplies the missing action labels that make these demonstrations usable for policy learning.

\section{Limitations and Future Work}
\label{sec:limitations}
While \method{} synthesizes useful actions across a range of unseen tasks, a few limitations remain.

First, synthesized-action quality depends on coverage of the training data corpus, and commands outside the training distribution may be difficult to synthesize. Scaling the source corpus to more diverse dexterous interactions may improve robustness and coverage. Additionally, although our generative formulation models potentially multimodal command distributions, our current inference averages multiple samples for smoothness, and we do not isolate its benefit from conditional residual prediction itself. The flow head outperformed a deterministic regressor in replay, though not significantly (Appendix~\ref{app:replay_baselines}), and the architecture was chosen empirically. A systematic study of architecture and formulation, including when generative models outperform deterministic predictors and how to exploit multiple action hypotheses, is left to future work.

Second, \method{} synthesizes joint-position commands rather than explicit force targets. The command--state residual implicitly captures how firmly the fingers press, but it also mixes in control latency and actuator dynamics, and the resulting force depends on the hand's low-level controller. \method{} also synthesizes only hand commands, leaving arm-level interaction forces to the retargeted wrist poses. Future work could incorporate tactile or force sensing, either as additional conditioning or as supervision in the source data, and extend synthesis to arm commands.

Finally, the learned residual is specific to the hand and controller that produced the teleoperation data, so changing the controller or robot embodiment requires new teleoperation data and retraining. Training one synthesis model across several hands or controllers, conditioned on their parameters, or adapting to a new setup with a small amount of teleoperation data are promising directions. Another natural extension is to apply \method{} to hand poses estimated from egocentric human video, which would remove the need for wearable hardware and allow learning from even larger sources of human demonstrations.

\section{Conclusion}
Wearable interfaces such as motion-capture gloves make dexterous demonstrations easier and faster to collect than robot teleoperation, but they record only hand kinematics, not the joint commands needed to make and sustain contact. We presented \method{}, which learns the residual between commanded and measured joint positions from multitask robot data, conditioned on past and future RGB images and joint states, and applies the trained model zero-shot to synthesize these commands for glove demonstrations of unseen tasks. On tasks excluded from \method{} training, synthesized actions improve average replay success by 57.1 percentage points over State-copy across seven tasks and raise average policy success by 54 percentage points, from 32\% to 86\%, across five tasks, with the largest gains on contact-sensitive tasks such as mug grasping and test tube insertion. Since glove collection does not require operating the robot, it yields 3.1--7.2$\times$ as many successful demonstrations per person-hour as teleoperation, and policies trained on these demonstrations with \method{} labels outperform task-specific teleoperation policies at matched collection effort. Together, these results suggest that robot teleoperation data can serve as reusable supervision for the relationship between observed hand kinematics and robot commands for a given hand and controller, turning human demonstrations of new tasks into a scalable source of training data for contact-rich dexterous manipulation without target-task robot data.

\subsection*{Acknowledgement}
We thank Guanya Shi, Yunlong Song, Tsun-Hsuan Wang, Cunxi Dai, Yen-Jen Wang, Yunhai Feng, Samuel Jin, and other members of the Cornell Robotics Lab for valuable discussions. We are grateful to William Tanassi-Dreyer, Gianna Calderon, Brice Tugbenyoh, Charlie Jia, and other members of the Genesis AI operations team for their support with hardware and data. We also thank Xinyao Li for valuable feedback on design and visual presentation.

\subsection*{AI use statement}
We used Claude Code, ChatGPT, and Gemini to assist with manuscript polishing, literature review, code development and debugging, and improving the clarity and presentation of the paper. All AI-generated outputs were reviewed and verified by the authors.


\subsection*{Reproducibility statement}
The model training and retargeting procedures are fully specified in Sec.~\ref{subsec:recovery_training}--\ref{subsec:bc} and Appendices~\ref{app:bc_details}, \ref{app:gas_details}, and~\ref{app:retargeting}, including architectures, hyperparameters, random seeds, and data splits. The evaluation protocol, stage rubrics, and statistical analysis are described in Appendix~\ref{app:eval_protocol}, with dataset collection and effort details provided in Appendix~\ref{app:data_effort}.

\bibliography{references}

@inproceedings{lin2025learning,
  author = {Lin, Toru and Zhang, Yu and Li, Qiyang and Qi, Haozhi and Yi, Brent and Levine, Sergey and Malik, Jitendra},
  title = {Learning Visuotactile Skills with Two Multifingered Hands},
  booktitle = {2025 IEEE International Conference on Robotics and Automation (ICRA)},
  pages = {5637--5643},
  year = {2025},
  doi = {10.1109/ICRA55743.2025.11128180},
  url = {https://ieeexplore.ieee.org/document/11128180}
}

@inproceedings{chi2024umi,
  author = {Chi, Cheng and Xu, Zhenjia and Pan, Chuer and Cousineau, Eric and Burchfiel, Benjamin and Feng, Siyuan and Tedrake, Russ and Song, Shuran},
  title = {Universal Manipulation Interface: In-the-Wild Robot Teaching Without In-the-Wild Robots},
  booktitle = {Proceedings of Robotics: Science and Systems},
  year = {2024},
  doi = {10.15607/RSS.2024.XX.045},
  url = {https://www.roboticsproceedings.org/rss20/p045.html}
}

@inproceedings{wang2024dexcap,
  author = {Wang, Chen and Shi, Haochen and Wang, Weizhuo and Zhang, Ruohan and Fei-Fei, Li and Liu, C. Karen},
  title = {{DexCap}: Scalable and Portable Mocap Data Collection System for Dexterous Manipulation},
  booktitle = {Proceedings of Robotics: Science and Systems},
  year = {2024},
  doi = {10.15607/RSS.2024.XX.043},
  url = {https://www.roboticsproceedings.org/rss20/p043.html}
}

@inproceedings{li2025maniptrans,
  author = {Li, Kailin and Li, Puhao and Liu, Tengyu and Li, Yuyang and Huang, Siyuan},
  title = {{ManipTrans}: Efficient Dexterous Bimanual Manipulation Transfer via Residual Learning},
  booktitle = {Proceedings of the IEEE/CVF Conference on Computer Vision and Pattern Recognition},
  year = {2025},
  url = {https://maniptrans.github.io/}
}

@misc{pan2025spider,
  author = {Pan, Chaoyi and Wang, Changhao and Qi, Haozhi and Liu, Zixi and Bharadhwaj, Homanga and Sharma, Akash and Wu, Tingfan and Shi, Guanya and Malik, Jitendra and Hogan, Francois},
  title = {{SPIDER}: Scalable Physics-Informed Dexterous Retargeting},
  year = {2025},
  eprint = {2511.09484},
  archivePrefix = {arXiv},
  primaryClass = {cs.RO},
  url = {https://arxiv.org/abs/2511.09484}
}

@inproceedings{lipman2023flowmatching,
  author = {Lipman, Yaron and Chen, Ricky T. Q. and Ben-Hamu, Heli and Nickel, Maximilian and Le, Matt},
  title = {Flow Matching for Generative Modeling},
  booktitle = {International Conference on Learning Representations},
  year = {2023},
  url = {https://arxiv.org/abs/2210.02747}
}

@inproceedings{xu2025dexumi,
  author = {Xu, Mengda and Zhang, Han and Hou, Yifan and Xu, Zhenjia and Fan, Linxi and Veloso, Manuela and Song, Shuran},
  title = {{DexUMI}: Using Human Hand as the Universal Manipulation Interface for Dexterous Manipulation},
  booktitle = {Proceedings of the 9th Conference on Robot Learning},
  series = {Proceedings of Machine Learning Research},
  volume = {305},
  pages = {437--459},
  publisher = {PMLR},
  year = {2025},
  url = {https://proceedings.mlr.press/v305/xu25b.html}
}

@misc{lbmtri2025,
  title={A Careful Examination of Large Behavior Models for Multitask Dexterous Manipulation}, 
  author={{TRI LBM Team} and Jose Barreiros and Andrew Beaulieu and Aditya Bhat and Rick Cory and Eric Cousineau and Hongkai Dai and Ching-Hsin Fang and Kunimatsu Hashimoto and Muhammad Zubair Irshad and Masha Itkina and Naveen Kuppuswamy and Kuan-Hui Lee and Katherine Liu and Dale McConachie and Ian McMahon and Haruki Nishimura and Calder Phillips-Grafflin and Charles Richter and Paarth Shah and Krishnan Srinivasan and Blake Wulfe and Chen Xu and Mengchao Zhang and Alex Alspach and Maya Angeles and Kushal Arora and Vitor Campagnolo Guizilini and Alejandro Castro and Dian Chen and Ting-Sheng Chu and Sam Creasey and Sean Curtis and Richard Denitto and Emma Dixon and Eric Dusel and Matthew Ferreira and Aimee Goncalves and Grant Gould and Damrong Guoy and Swati Gupta and Xuchen Han and Kyle Hatch and Brendan Hathaway and Allison Henry and Hillel Hochsztein and Phoebe Horgan and Shun Iwase and Donovon Jackson and Siddharth Karamcheti and Sedrick Keh and Joseph Masterjohn and Jean Mercat and Patrick Miller and Paul Mitiguy and Tony Nguyen and Jeremy Nimmer and Yuki Noguchi and Reko Ong and Aykut Onol and Owen Pfannenstiehl and Richard Poyner and Leticia Priebe Mendes Rocha and Gordon Richardson and Christopher Rodriguez and Derick Seale and Michael Sherman and Mariah Smith-Jones and David Tago and Pavel Tokmakov and Matthew Tran and Basile Van Hoorick and Igor Vasiljevic and Sergey Zakharov and Mark Zolotas and Rares Ambrus and Kerri Fetzer-Borelli and Benjamin Burchfiel and Hadas Kress-Gazit and Siyuan Feng and Stacie Ford and Russ Tedrake},
  year={2025},
  eprint={2507.05331},
  archivePrefix={arXiv},
  primaryClass={cs.RO},
  url={https://arxiv.org/abs/2507.05331}, 
}

@misc{zhang2025doglove,
  author = {Zhang, Han and Hu, Songbo and Yuan, Zhecheng and Xu, Huazhe},
  title = {{DOGlove: Dexterous Manipulation with a Low-Cost Open-Source Haptic Force Feedback Glove}},
  year = {2025},
  eprint = {2502.07730},
  archivePrefix = {arXiv},
  url = {https://arxiv.org/abs/2502.07730}
}

@misc{liu2025vitamin,
  author = {Liu, Fangchen and Li, Chuanyu and Qin, Yihua and Xu, Jing and Abbeel, Pieter and Chen, Rui},
  title = {{ViTaMIn: Learning Contact-Rich Tasks Through Robot-Free Visuo-Tactile Manipulation Interface}},
  year = {2025},
  eprint = {2504.06156},
  archivePrefix = {arXiv},
  url = {https://arxiv.org/abs/2504.06156}
}

@misc{mandi2025dexmachina,
  author = {Mandi, Zhao and Hou, Yifan and Fox, Dieter and Narang, Yashraj and Mandlekar, Ajay and Song, Shuran},
  title = {{DexMachina: Functional Retargeting for Bimanual Dexterous Manipulation}},
  year = {2025},
  eprint = {2505.24853},
  archivePrefix = {arXiv},
  url = {https://arxiv.org/abs/2505.24853}
}

@misc{yin2025osmo,
  author = {Yin, Jessica and Qi, Haozhi and Wi, Youngsun and Kundu, Sayantan and Lambeta, Mike and Yang, William and Wang, Changhao and Wu, Tingfan and Malik, Jitendra and Hellebrekers, Tess},
  title = {{OSMO: Open-Source Tactile Glove for Human-to-Robot Skill Transfer}},
  year = {2025},
  eprint = {2512.08920},
  archivePrefix = {arXiv},
  url = {https://arxiv.org/abs/2512.08920}
}

@misc{choi2026umift,
  author = {Choi, Hojung and Hou, Yifan and Pan, Chuer and Hong, Seongheon and Patel, Austin and Xu, Xiaomeng and Cutkosky, Mark R. and Song, Shuran},
  title = {{In-the-Wild Compliant Manipulation with UMI-FT}},
  year = {2026},
  eprint = {2601.09988},
  archivePrefix = {arXiv},
  url = {https://arxiv.org/abs/2601.09988}
}

@misc{lin2026artglove,
  author = {Lin, Changyi and Zhao, Ding},
  title = {{ART-Glove: Articulated Tactile Glove for Contact-Grounded Dexterous Interaction Capture}},
  year = {2026},
  eprint = {2606.16370},
  archivePrefix = {arXiv},
  url = {https://arxiv.org/abs/2606.16370}
}

@misc{zhu2026chord,
  author = {Zhu, Xinghao and Liu, Zixi and Jain, Shalin and Li, Chenran and Noori, Milad and Lin, Michael Andres and Zhao, Huihua and Welsh, John and Verghese, Mrinal and Liu, Wei and Wang, Tingwu and Da, Xingye and Luo, Zhengyi and Kulkarni, Vishal and Bhatti, Naema and Zhu, Yuke and Fan, Linxi and Wen, Bowen and Xu, Danfei and Pouya, Soha and Chang, Yan},
  title = {{Learning Dexterous Manipulation Using Contact Wrench Guidance From Human Demonstration}},
  year = {2026},
  eprint = {2607.00033},
  archivePrefix = {arXiv},
  url = {https://arxiv.org/abs/2607.00033}
}

@inproceedings{feng2026regrind,
  author = {Feng, Yunhai and Leung, Natalie and Wang, Jiaxuan and Yang, Lujie and Qi, Haozhi and Culbertson, Preston},
  title = {{REGRIND}: A Minimalist Retargeting-Guided Reinforcement Learning Recipe for Dexterous Manipulation},
  booktitle = {Proceedings of the Conference on Robot Learning},
  year = {2026}
}

@inproceedings{hsieh2025learning,
            title={Learning Dexterous Manipulation Skills from Imperfect Simulations},
            author={Hsieh, Elvis and Hsieh, Wen-Han and Wang, Yen-Jen and Lin, Toru and Malik, Jitendra and Sreenath, Koushil and Qi, Haozhi},
            booktitle={International Conference on Robotics \& Automation (ICRA)},
            year={2026}
         }

@article{pan2026beyondbinary,
  author = {Pan, Jiahe and Coros, Stelian and Malik, Jitendra and Lin, Toru},
  title = {Beyond Binary: Sim-to-Real Dexterous Manipulation with Physics-Grounded Contact Representation},
  journal = {arXiv preprint arXiv:2605.28812},
  year = {2026}
}

@inproceedings{qin2023dexpoint,
  author = {Qin, Yuzhe and Huang, Binghao and Yin, Zhao-Heng and Su, Hao and Wang, Xiaolong},
  title = {{DexPoint}: Generalizable Point Cloud Reinforcement Learning for Sim-to-Real Dexterous Manipulation},
  booktitle = {Proceedings of the 6th Conference on Robot Learning},
  pages = {594--605},
  year = {2023},
  volume = {205},
  series = {Proceedings of Machine Learning Research},
  publisher = {PMLR},
  url = {https://proceedings.mlr.press/v205/qin23a.html}
}

@inproceedings{lin2025twisting,
  author = {Lin, Toru and Yin, Zhao-Heng and Qi, Haozhi and Abbeel, Pieter and Malik, Jitendra},
  title = {Twisting Lids Off with Two Hands},
  booktitle = {Proceedings of the 8th Conference on Robot Learning},
  pages = {5220--5235},
  year = {2025},
  volume = {270},
  series = {Proceedings of Machine Learning Research},
  publisher = {PMLR},
  url = {https://proceedings.mlr.press/v270/lin25c.html}
}

@inproceedings{heng2026vitacformer,
  author    = {Heng, Liang and Geng, Haoran and Zhang, Kaifeng and Abbeel, Pieter and Malik, Jitendra},
  title     = {{ViTacFormer}: Learning Cross-Modal Representation for Visuo-Tactile Dexterous Manipulation},
  booktitle = {Proceedings of Robotics: Science and Systems},
  year      = {2026},
  address   = {Sydney, Australia},
  month     = {July},
  doi       = {10.15607/RSS.2026.XXII.129}
}

@inproceedings{torabi2018behavioral,
  title     = {Behavioral Cloning from Observation},
  author    = {Torabi, Faraz and Warnell, Garrett and Stone, Peter},
  booktitle = {Proceedings of the Twenty-Seventh International Joint Conference on Artificial Intelligence (IJCAI-18)},
  pages     = {4950--4957},
  year      = {2018},
  doi       = {10.24963/ijcai.2018/687},
  url       = {https://doi.org/10.24963/ijcai.2018/687}
}

@inproceedings{baker2022video,
  title     = {{Video PreTraining (VPT): Learning to Act by Watching Unlabeled Online Videos}},
  author    = {Baker, Bowen and Akkaya, Ilge and Zhokhov, Peter and Huizinga, Joost and Tang, Jie and Ecoffet, Adrien and Houghton, Brandon and Sampedro, Raul and Clune, Jeff},
  booktitle = {Advances in Neural Information Processing Systems},
  volume    = {35},
  pages     = {24639--24654},
  year      = {2022},
  url       = {https://proceedings.neurips.cc/paper_files/paper/2022/hash/9c7008aff45b5d8f0973b23e1a22ada0-Abstract-Conference.html}
}

@inproceedings{zhao2023learning,
  title     = {Learning Fine-Grained Bimanual Manipulation with Low-Cost Hardware},
  author    = {Zhao, Tony Z. and Kumar, Vikash and Levine, Sergey and Finn, Chelsea},
  booktitle = {Robotics: Science and Systems},
  year      = {2023},
  doi       = {10.15607/RSS.2023.XIX.016}
}

@inproceedings{chi2023diffusionpolicy,
  title     = {Diffusion Policy: Visuomotor Policy Learning via Action Diffusion},
  author    = {Chi, Cheng and Feng, Siyuan and Du, Yilun and Xu, Zhenjia
               and Cousineau, Eric and Burchfiel, Benjamin and Song, Shuran},
  booktitle = {Proceedings of Robotics: Science and Systems},
  year      = {2023}
}

@inproceedings{tao2025dexwild,
  title     = {{DexWild}: Dexterous Human Interactions for In-the-Wild Robot Policies},
  author    = {Tao, Tony and Srirama, Mohan Kumar and Liu, Jason Jingzhou and Shaw, Kenneth and Pathak, Deepak},
  booktitle = {Robotics: Science and Systems},
  year      = {2025}
}
\bibliographystyle{iclr2027_conference}

\appendix
\section{Behavior Cloning Policy Training Details}
\label{app:bc_details}

\paragraph{Policy architecture.}
The policy receives three current-frame RGB images at $256 \times 256$ resolution, the robot state, and a task instruction. The 52-dimensional state contains end-effector positions (6 dimensions), axis-angle orientations (6 dimensions), and hand joint angles (40 dimensions). Actions specify absolute targets in the same representation, predicted in 32-step chunks at a demonstration frequency of 30~Hz. States and actions are normalized per dimension to $[-1,1]$ using training-set statistics.

We use a DINOv3 ViT-B/16 vision encoder and a conditional flow-matching transformer with 8 blocks, hidden dimension 1536, and 32 attention heads. Conditioning combines visual features, proprioception, and a 384-dimensional task embedding from a frozen \texttt{all-MiniLM-L6-v2} sentence encoder. The task instruction is fixed within each single-task dataset. The vision encoder and action model are fine-tuned jointly.

\paragraph{Initialization and fine-tuning.}
All policies are initialized from the same policy pretrained on 3,381 teleoperation episodes spanning pick-and-place tasks from \method{}'s training corpus (Table ~\ref{tab:training_tasks}). We fine-tune each policy for 25,000 steps and evaluate the final exponential moving average (EMA) checkpoint, without validation-based checkpoint selection. Each downstream dataset reserves 50 episodes for validation using split seed 42. Label variants of the same glove dataset share identical splits; teleoperation baselines use separate splits of their own datasets. All comparisons use the same initialization and training settings.

\paragraph{Training objective and optimization.}
We train with conditional flow matching over action chunks. Per-dimension losses for end-effector positions, orientations, and hand joints are weighted by 1.0, 1.0, and 0.15, respectively, giving the three groups equal total dimensional weight. Optimization settings are listed in Table~\ref{tab:bc_hyperparameters}. Each run takes approximately 10--12 hours on eight NVIDIA H100 GPUs.

\paragraph{Inference and deployment.}
We generate action chunks from standard Gaussian noise using 10 forward Euler steps with $\Delta t=0.1$, clipping to $[-1,1]$ after each update before converting the final predictions back to absolute commands. The policy generates chunks asynchronously at 2~Hz while commands execute at 30~Hz. New chunks are blended into the executing trajectory to smooth transitions.

\section{Real-World Evaluation Protocol}
\label{app:eval_protocol}

\begin{table}[t]
    \centering
    \caption{Behavior-cloning fine-tuning settings.}
    \label{tab:bc_hyperparameters}
    \begin{tabular}{ll}
        \hline
        Parameter & Value \\
        \hline
        Optimizer & AdamW \\
        Learning rate & $10^{-4}$ \\
        AdamW $(\beta_1,\beta_2)$ & $(0.95, 0.999)$ \\
        Weight decay & $10^{-4}$ \\
        Learning-rate schedule & Cosine decay \\
        Warmup steps & 500 \\
        Minimum learning rate & $10^{-5}$ \\
        Gradient clipping & Maximum norm 1.0 \\
        Global batch size & 512 (64 per GPU) \\
        Training seed & 2 \\
        EMA decay ramp power & 0.75 \\
        Maximum EMA decay & 0.9999 \\
        \hline
    \end{tabular}
\end{table}

\paragraph{Metrics and scoring.}
For downstream policy evaluation, each rollout receives an ordered stage score $s_i\in\{0,\dots,K\}$ with $K=5$, where a stage counts only if all preceding stages are completed. Over $N=20$ trials,
\begin{equation}
    \mathrm{Progress}=\frac{1}{NK}\sum_{i=1}^{N}s_i,\qquad
    \mathrm{Success}=\frac{1}{N}\sum_{i=1}^{N}\mathbb{I}[s_i=K].
\end{equation}
Table~\ref{tab:rubric} defines the task-specific stages.

For action replay, we report task success. Shared tasks use the same stage-5 criterion as downstream evaluation. Rubik's-cube manipulation succeeds if the robot picks up the cube, rotates it, and places it back on the table; USB unplugging succeeds if the USB connector is fully removed from its port.

\paragraph{Statistical analysis.}
To account for uncertainty from the finite number of real-world rollouts, we model binary task success as a Bernoulli random variable with unknown success probability $p$. Following \citet{lbmtri2025}, we place a uniform prior over $p$:
\begin{equation}
    p \sim \mathrm{Beta}(1,1).
\end{equation}
After observing $S$ successful and $F$ failed rollouts, the posterior is
\begin{equation}
    p \mid S,F \sim \mathrm{Beta}(S+1,F+1).
\end{equation}
The violin plots in Figures~\ref{fig:openloop_eval} and~\ref{fig:real_world_eval} show these posterior densities. The reported point estimate is the empirical success rate $S/(S+F)$.

We compare methods using two-sided Fisher's exact tests on pairwise success/failure counts, using per-task counts for individual tasks and pooled counts for the aggregate comparison. Tests use $\alpha=0.05$ without multiple-comparison correction. Although evaluations use matched initial configurations, these tests treat the samples as independent and do not account for pairing. Results are summarized with a compact letter display (CLD): methods sharing a letter have no statistically significant difference under these tests, while methods with no letter in common differ significantly. A nonsignificant comparison does not establish equivalent performance.

\paragraph{Initialization protocol.}
For each task, we randomly select 20 held-out glove trajectories that are excluded from BC training. Each trial begins from the robot initialization pose recorded in the first frame of the corresponding held-out trajectory, and this pose is identical across all conditions for that trajectory. We overlay the first egocentric-camera frame of the reference trajectory on the live camera view and manually align the object with its reference position. All conditions use the same 20 reference trajectories and object-alignment procedure.

\begin{table}[t]
    \centering
    \caption{Ordered stages for downstream policy evaluation. Each trial receives the highest stage whose preceding stages are all complete. A score of 0 indicates that the first stage was not reached; success requires stage 5.}
    \label{tab:rubric}
    \small
    \renewcommand{\arraystretch}{1.15}
    \begin{tabularx}{\linewidth}{@{}c@{\hspace{1.2em}}X@{\hspace{1.5em}}X@{}}
        \toprule
        \textbf{Stage} & \textbf{Test Tube Insertion} & \textbf{Cap Twisting} \\
        \cmidrule(r){1-1}\cmidrule(lr){2-2}\cmidrule(l){3-3}
        1 & Test tube reached & Bottle reached \\
        2 & Grasp pose reached & Bottle grasped with the left hand \\
        3 & Test tube lifted & Initial rotations executed \\
        4 & Test tube transported to the block & Rotation sustained \\
        5 & Test tube inserted into the block & All rotations completed \\
        \midrule
        \textbf{Stage} & \textbf{Towel Folding} & \textbf{Mug-top / Mug-rim Grasping} \\
        \cmidrule(r){1-1}\cmidrule(lr){2-2}\cmidrule(l){3-3}
        1 & Towel reached & Mug reached \\
        2 & One edge grasped & Grasp pose reached \\
        3 & Both edges grasped & Contact established \\
        4 & Folding motion executed & Mug lifted off the table \\
        5 & Fold completed & Lift sustained \\
        \bottomrule
    \end{tabularx}
\end{table}

\FloatBarrier

\section{Action Synthesis Training and Evaluation}
\label{app:gas_details}

\paragraph{Observations and targets.}
The model jointly processes the 40 joint angles of both hands. For each query frame $t$, it uses 16 state frames ending at $t$ and 4 future state frames, together with RGB observations at $t-4$, $t$, and $t+4$ from the egocentric and two wrist cameras. The target is a four-frame command--state residual chunk, corresponding to approximately 0.13~s at 30~Hz. We train on standardized residuals using the flow-matching objective in Eq.~\ref{eq:fm}, with equal weighting across residual dimensions.

\paragraph{Model architecture.}
Images are encoded at $224 \times 224$ resolution using a DINOv3 ViT-S/16 backbone shared across cameras and fine-tuned jointly with the model. Image features are pooled to 16 tokens per image, and each joint-state frame is represented by one token. All tokens have dimension 768 and receive learned modality and relative-time embeddings; image tokens additionally receive camera and patch-position embeddings. An 8-layer Transformer encoder with 12 attention heads, feed-forward dimension 3072, and dropout 0.1 processes the tokens. Its output is mean-pooled into a 768-dimensional conditioning vector.

The flow-matching velocity model is an MLP with three hidden layers of width 1536 and SiLU activations. It receives the noisy residual chunk, a flow-time embedding, and the conditioning vector, and predicts a 160-dimensional velocity. The complete model contains 86.8 million parameters.

\paragraph{Training data and optimization.}
\method{} is trained on a multitask bimanual teleoperation corpus collected across multiple robot stations sharing the same hardware configuration as our evaluation setup. Each episode contains images from the egocentric and wrist cameras, measured joint states and commanded joint targets for both hands, and arm end-effector poses at 30\,Hz. The corpus contains 11{,}564 episodes (77.1\,h) across 31 tasks in six families: pick-and-place (24\% of hours), hanging objects on racks (23\%), insertion and transfer (21\%), pouring (16\%), multi-object sorting (11\%), and button or key pressing (5\%). About half of the episodes are bimanual. We train on this natural mixture without task re-weighting. The corpus is task-disjoint from all evaluation tasks. {Table~\ref{tab:training_tasks} lists all 31 tasks
in the training corpus.}

We train for 10 epochs on eight NVIDIA H100 GPUs, taking approximately 15.4 hours. The vision backbone uses a learning rate 100 times lower than the rest of the model. All reported synthesis results use the final exponential moving average (EMA) checkpoint, without validation-based checkpoint selection. Table~\ref{tab:gas_hyperparameters} summarizes the optimization settings.

\begin{table}[t]
    \centering
    \caption{Action-synthesis model training settings.}
    \label{tab:gas_hyperparameters}
    \begin{tabular}{ll}
        \hline
        Parameter & Value \\
        \hline
        Optimizer & AdamW \\
        Learning rate (head / vision backbone) & $10^{-4}$ / $10^{-6}$ \\
        AdamW $(\beta_1,\beta_2)$ & $(0.9, 0.999)$ \\
        Weight decay & $10^{-4}$ \\
        Learning-rate schedule & Linear warmup + cosine decay \\
        Warmup steps & 2,000 \\
        Minimum learning rate & $0.1 \times$ base rate \\
        Gradient clipping & Maximum norm 1.0 \\
        Global batch size & 256 (32 per GPU) \\
        Training steps & 306,850 (10 epochs) \\
        Mixed precision & bfloat16 \\
        Training seed & 0 \\
        EMA decay & 0.9995, from step 0 \\
        \hline
    \end{tabular}
\end{table}

\paragraph{Offline synthesis.}
At each frame, we sample four residual chunks from Gaussian noise using 25 forward Euler steps with $\Delta\lambda=0.04$. We average the four sampled chunks elementwise within each observation window, then uniformly average predictions from overlapping chunks for each frame. The resulting residual is converted back to joint-angle units and added to the retargeted hand state. Missing history or future context at episode boundaries is filled by repeating the first or last frame.

\paragraph{Synthesis model design choices.}
\label{app:replay_baselines}
We compare design choices for the synthesis model by replaying glove
demonstrations on the robot, keeping the retargeted arm commands fixed and varying
only the hand commands. We run 10 trials per variant on each of three held-out
tasks: mug-rim grasping, mug-top grasping, and test tube insertion. All learned
variants are trained on the same source corpus and split as \method{}.

The variants change one component at a time. For the \emph{prediction head}, the
deterministic regressor replaces the flow head with a residual regressor trained
with mean squared error, retaining the encoder, conditioning, and overlap
averaging. For the \emph{target}, the absolute-target variant uses the flow model
to predict joint-position commands directly instead of residuals. For
\emph{temporal aggregation}, the variant without chunk ensembling uses each
predicted chunk directly. As references, ridge regression predicts
command--state residuals linearly from the 20-frame joint-state window, and
State-copy uses the retargeted hand states as commands.

\begin{table}[htbp]
    \centering
    \small
    \caption{Open-loop replay success for synthesis design variants, out of 10
    trials per task.}
    \label{tab:rebuttal_replay}
    \begin{tabularx}{\linewidth}{@{}>{\raggedright\arraybackslash}Xrrrr@{}}
        \toprule
        Variant & Mug-rim & Mug-top & Test tube & Total \\
        \midrule
        State-copy & 0/10 & 3/10 & 0/10 & 3/30 (10\%) \\
        Ridge regression & 2/10 & 7/10 & 9/10 & 18/30 (60\%) \\
        Deterministic regressor & 5/10 & 9/10 & 8/10 & 22/30 (73\%) \\
        \method{}, absolute target & 9/10 & 10/10 & 9/10 & 28/30 (93\%) \\
        \method{}, without chunk ensembling & 10/10 & 10/10 & 9/10 & 29/30 (97\%) \\
        \method{} & 9/10 & 10/10 & 8/10 & 27/30 (90\%) \\
        \bottomrule
    \end{tabularx}
\end{table}

The flow head achieves higher overall success than the deterministic regressor (27/30 vs.\ 22/30), with the largest difference on mug-rim grasping (9/10 vs.\ 5/10). Predicting absolute commands (28/30) or removing chunk ensembling (29/30) yields similar success to \method{}. We keep residual targets and chunk ensembling because they produced smoother synthesized trajectories empirically.

\section{Data Collection Effort}
\label{app:data_effort}

This appendix details the data collection, throughput measurement, and effort
estimates summarized in Sec.~\ref{sec:teleop_comparison}, and the protocol for the matched-episode comparison in Table~\ref{tab:matched_episodes}.

\begin{figure}[!htbp]
    \centering
    \includegraphics[width=0.6\linewidth]{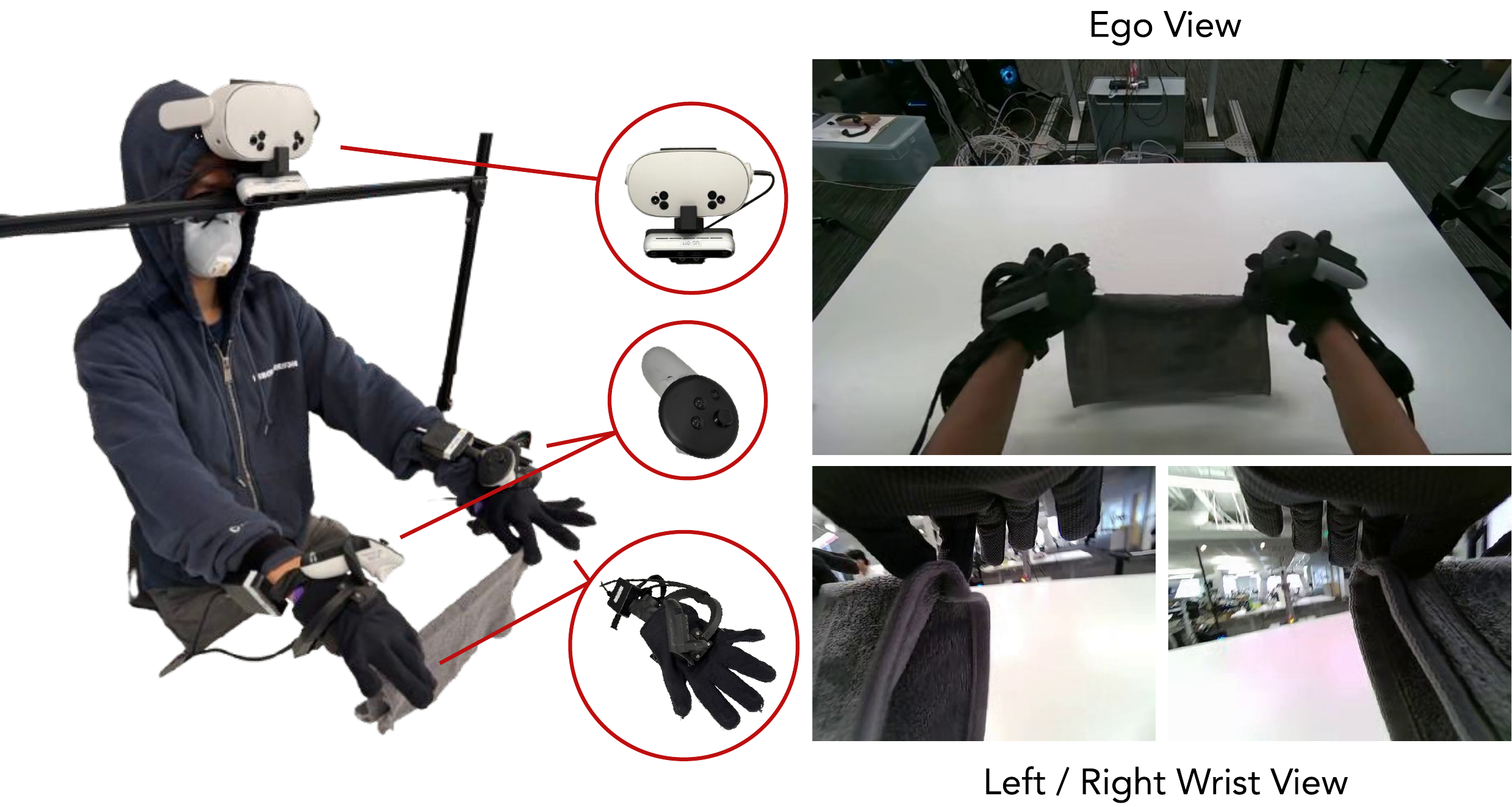}
    \caption{\textbf{Human data collection interface.}
    Left: wearable motion-capture setup.
    Right: RGB observations from the egocentric and left/right wrist cameras.}
    \label{fig:data_collection}
\end{figure}

\paragraph{Collection setup.}
Figure~\ref{fig:data_collection} shows the glove collection interface; the same
egocentric and wrist camera views are recorded during teleoperation. Teleoperation
provides no haptic feedback to the operator. A teleoperation episode is retained if
the robot completes the task, and a glove episode is retained if the demonstrator
completes it, using the same stage-5 criterion as policy evaluation
(Table~\ref{tab:rubric}).

\paragraph{Collection throughput and effort.}
For each interface and task, we run one 15-minute continuous collection trial with the same staffing as data collection, with operators familiar with the interface but performing the task for the first time. The timer includes resets, re-randomization, and failed attempts, and excludes setup and calibration for both interfaces. Per person-hour, glove collection yields 3.1--7.2$\times$ as many successful demonstrations as teleoperation (Table~\ref{tab:throughput}). This exceeds the dataset-size ratio on four of the five tasks and roughly equals it on test tube insertion, so the glove datasets required similar or fewer person-hours than the teleoperation datasets (an estimated 14.2 vs.\ 18.0 in total). The datasets compared at matched collection effort (Fig.~\ref{fig:real_world_eval}; Table~\ref{tab:matched_episodes}) were therefore collected with comparable effort. These estimates are approximate, since each rate comes from a single trial, and cover per-task collection only.

\begin{table}[t]
\centering
\small
\caption{Successful demonstrations collected in one 15-minute trial per interface and
task, with glove-to-teleoperation ratios. \emph{Per person-hour}: two people for
teleoperation and one for glove collection. \emph{Dataset size}: episode ratio of
the training datasets (towel folding: 302 teleoperation and 1{,}028 glove episodes;
other tasks in Table~\ref{tab:matched_episodes}).}
\label{tab:throughput}
\begin{tabular}{@{}lccccc@{}}
\toprule
& Mug-rim & Mug-top & Towel & Cap & Test tube \\
\midrule
Teleop.          & 64           & 49           & 50           & 21           & 42 \\
Glove            & 145          & 176          & 103          & 44           & 65 \\
\midrule
Glove / Teleop.  & 2.27$\times$ & 3.59$\times$ & 2.06$\times$ & 2.10$\times$ & 1.55$\times$ \\
Per person-hour  & 4.53$\times$ & 7.18$\times$ & 4.12$\times$ & 4.19$\times$ & 3.10$\times$ \\
Dataset size     & 3.00$\times$ & 2.30$\times$ & 3.40$\times$ & 3.60$\times$ & 3.27$\times$ \\
\bottomrule
\end{tabular}
\end{table}

\paragraph{Matched-episode comparison.}
For each task, we draw one uniformly random subset of the glove dataset with the
teleoperation episode count, label it with \method{}, and apply the same
validation-split protocol as for the full datasets (Appendix~\ref{app:bc_details}).
We omit towel folding, where \method{} labels give little gain over State-copy
(Fig.~\ref{fig:real_world_eval}). All three conditions are evaluated in one
session, separate from the evaluation in Fig.~\ref{fig:real_world_eval}, with the
object placed at a single fixed position and the robot starting from a fixed initial pose, for 10 trials per condition and task. Compared with Fig.~\ref{fig:real_world_eval}, teleoperation policies score higher under the fixed configuration, while matched-effort \method{} policies are nearly unchanged, consistent with the fixed configuration removing the benefit of broader coverage.




\section{Glove-to-Robot Hand Retargeting}
\label{app:retargeting}

The glove records five fingertip poses per hand, each consisting of a position $p_{t,f}\in\mathbb{R}^3$ and an orientation $R_{t,f}\in SO(3)$ in the palm frame. We obtain the retargeted hand state $\tilde{s}_t\in\mathbb{R}^{20}$ by solving inverse kinematics (IK) on the robot hand model. All glove demonstrations use the same retargeter for action synthesis, behavior cloning, and open-loop replay. Arm trajectories use the recorded wrist poses.

\paragraph{Fingertip IK.}
For each frame and hand, we solve
\begin{equation}
\tilde{s}_t = \arg\min_{q_{\min}\le q\le q_{\max}}
\; w_p\,\mathcal{L}_{\mathrm{pos}}(q) + w_r\,\mathcal{L}_{\mathrm{rot}}(q)
 + w_u\,\mathcal{L}_{\mathrm{joint}}(q) + w_\tau\,\mathcal{L}_{\mathrm{smooth}}(q),
\label{eq:rt_ik}
\end{equation}
with
\begin{align*}
\mathcal{L}_{\mathrm{pos}}(q) &= \textstyle\sum_{f} \lVert \mathrm{FK}^{p}_f(q) - \hat p_{t,f} \rVert_2^2, &
\mathcal{L}_{\mathrm{rot}}(q) &= \textstyle\sum_{f} \theta\big(\mathrm{FK}^{R}_f(q),\hat R_{t,f}\big)^2, \\
\mathcal{L}_{\mathrm{joint}}(q) &= \textstyle\sum_{f} \big(q_{f,\mathrm{pip}} - q_{f,\mathrm{dip}}\big)^2, &
\mathcal{L}_{\mathrm{smooth}}(q) &= \lVert q - \tilde{s}_{t-1}\rVert_2^2.
\end{align*}

Here, $\mathrm{FK}^{p}_f$ and $\mathrm{FK}^{R}_f$ denote robot fingertip position and orientation, $\theta$ is the geodesic angle between rotations, and $(\hat{p}_{t,f},\hat{R}_{t,f})$ are the target fingertip poses derived from the glove measurements. The joint loss couples each finger's PIP and DIP joints, while the smoothness loss penalizes changes between consecutive configurations. We use $w_p=1$, $w_r=10^{-5}$, $w_u=10^{-2}$, and $w_\tau=10^{-4}$. We solve with IPOPT, warm-starting each frame from the previous solution. The little-finger target is shifted by 2~cm along its local axis to account for the robot's longer little finger.

We assign a small orientation weight because human fingertip positions and orientations may not be simultaneously reachable by the robot hand. In our setup, increasing $w_r$ to $10^{-3}$ shifts the thumb and index fingertips by approximately 8--9~mm and loosens precision grasps. We therefore use $w_r=10^{-5}$ to prioritize fingertip positions while retaining orientation guidance.

\begin{table*}[!htbp]
    \centering
    \footnotesize
    \setlength{\tabcolsep}{5pt}
    \renewcommand{\arraystretch}{1.2}
    \caption{The 31 tasks in the training corpus. The training and evaluation task sets are disjoint.}
    \label{tab:training_tasks}
    \begin{tabularx}{\linewidth}{@{}r
        >{\raggedright\arraybackslash}X
        >{\raggedright\arraybackslash}p{0.145\linewidth}
        >{\raggedright\arraybackslash}p{0.19\linewidth}
        >{\raggedright\arraybackslash}p{0.17\linewidth}@{}}
        \toprule
        \textbf{ID} & \textbf{Task} & \textbf{Family} &
        \textbf{Manipulated object} & \textbf{Target or fixture} \\
        \midrule
        1  & Dispose the pomegranate into the food waste bin & pick \& place & pomegranate & food waste bin \\
        \addlinespace[2pt]
        2  & Hang 3 teacups on the cup holder & hanging & teacups ($\times$3) & cup holder \\
        3  & Hang 3 teacups on the cup holder rod & hanging & teacups ($\times$3) & cup holder rod \\
        4  & Hang over-ear headphones on headphone stand & hanging & over-ear headphones & headphone stand \\
        5  & Hang square towel on book rack & hanging & square towel & book rack \\
        6  & Hang t-shirt on book rack & hanging & t-shirt & book rack \\
        7  & Hang the backpack on the S-hook & hanging & backpack & S-hook \\
        8  & Hang the cutlery bin on dish rack & hanging & cutlery bin & dish rack \\
        \addlinespace[2pt]
        9  & Insert the book into the document holder & insertion / transfer & book & document holder \\
        10 & Insert toothpaste into the toothbrush holder & insertion / transfer & toothpaste tube & toothbrush holder \\
        \addlinespace[2pt]
        11 & Pick up the corn and place it in the plate & pick \& place & corn & plate \\
        12 & Pick up the cucumber and place it in the plate & pick \& place & cucumber & plate \\
        13 & Pick up the grapes and place it in the plate & pick \& place & grapes & plate \\
        14 & Pick up the grapes and place it in the round basket & pick \& place & grapes & round basket \\
        15 & Pick up the mouse and place it in the plate & pick \& place & computer mouse & plate \\
        16 & Pick up the mouse and place it in the round basket & pick \& place & computer mouse & round basket \\
        17 & Pick up the orange and place it in the plate & pick \& place & orange & plate \\
        18 & Pick up the orange and place it in the round basket & pick \& place & orange & round basket \\
        19 & Pick up the red apple and place it in the round basket & pick \& place & red apple & round basket \\
        20 & Pick up the toy pony and place it in the plate & pick \& place & toy pony & plate \\
        21 & Pick up the toy pony and place it in the round basket & pick \& place & toy pony & round basket \\
        \addlinespace[2pt]
        22 & Place 10 objects into 3 containers & sorting & 10 assorted objects (not itemized in metadata) & 3 containers \\
        \addlinespace[2pt]
        23 & Pour coffee beans from coffee jar into bowl & pouring & coffee jar (coffee beans) & bowl \\
        24 & Pour raisins from cup into the bowl & pouring & cup (raisins) & bowl \\
        25 & Pour raisins from wine glass into the bowl & pouring & wine glass (raisins) & bowl \\
        26 & Pour strawberries from bowl into mixing bowl & pouring & bowl (strawberries) & mixing bowl \\
        \addlinespace[2pt]
        27 & Press Re-Fa-La on toy piano & pressing & toy piano keys (Re, Fa, La) & -- \\
        28 & Press number keys on calculator & pressing & calculator number keys & -- \\
        29 & Press the power button on the desk lamp remote control to turn on the desk lamp & pressing & desk lamp remote control (power button) & desk lamp \\
        \addlinespace[2pt]
        30 & Put the plum into the drawer organizer & pick \& place & plum & drawer organizer \\
        \addlinespace[2pt]
        31 & Transfer 4 test tubes between racks & insertion / transfer & test tubes ($\times$4) & test tube racks \\
        \bottomrule
    \end{tabularx}
\end{table*}
\end{document}